\pdfoutput=1
\documentclass[11pt]{article}

\usepackage[preprint]{acl}
\usepackage{times}
\usepackage[utf8]{inputenc}
\usepackage[T1]{fontenc}
\usepackage{booktabs}
\usepackage{array}
\usepackage{float}
\usepackage{multirow}
\usepackage{microtype}
\usepackage{xcolor}
\usepackage{tikz}
\usepackage{graphicx}
\usetikzlibrary{arrows.meta,positioning,fit}
\usepackage{hyperref}
\let\cite\citep
\definecolor{accentgreen}{HTML}{2F6F4F}
\hypersetup{
  colorlinks=true, linkcolor=accentgreen, citecolor=accentgreen,
  urlcolor=accentgreen, filecolor=accentgreen,
  pdfauthor={Jianhong Xin, Jake Schulte, Vinod Durairaj, Gary Chen, Rajeev Ranjan, Terry Ding, Juan Pablo De la Cruz Weinstein},
  pdftitle={BeliefGraph: Query-Independent Conflict Detection and Resolution for Long-Term Agent Memory},
  pdfsubject={},
  pdfkeywords={}
}

\title{BeliefGraph: Query-Independent Conflict Detection and
Resolution for Long-Term Agent Memory}

\author{%
  {\small Jianhong Xin} \\
  {\small Amazon} \\
  {\small \texttt{xijianho@amazon.com}} \And
  {\small Jake Schulte} \\
  {\small Amazon} \\
  {\small \texttt{jaschult@amazon.com}} \And
  {\small Vinod Durairaj} \\
  {\small Amazon} \\
  {\small \texttt{vinoddu@amazon.com}} \And
  {\small Gary Chen} \\
  {\small Amazon} \\
  {\small \texttt{gkchen@amazon.com}} \AND
  {\small Rajeev Ranjan} \\
  {\small Amazon} \\
  {\small \texttt{rvranjan@amazon.com}} \And
  {\small Terry Ding} \\
  {\small Amazon} \\
  {\small \texttt{tianyd@amazon.com}} \And
  {\small Aditya Nannapaneni} \\
  {\small Amazon} \\
  {\small \texttt{anannap@amazon.com}} \And
  {\small Juan Pablo De la Cruz Weinstein} \\
  {\small Amazon} \\
  {\small \texttt{jcruam@amazon.com}}
}

\begin{document}

\maketitle
\thispagestyle{plain}

\begin{abstract}
AI coworkers in a team's chat channels need one shared memory for many
people over many months. The hard problem for that memory is conflict,
not recall. A new fact on one topic can silently invalidate an older
judgment on another, and two people can disagree. We present
BeliefGraph, a memory layer that detects such cross-topic conflicts
when a fact is written, independent of any query, and settles them
under a contract, a rule file that each team writes. For one person the
newest statement wins. Across people, both statements stay until a
person decides, or a named owner of the topic wins. A language-model
agent compares each new fact with facts on linked wiki pages, and
deterministic code retires the losing fact and records the decision.
On a corporate-finance benchmark with planted cross-topic conflicts, we
score detection, resolution, serving, and answering separately, so a
correct answer cannot hide an unrepaired memory. In the single-person
setting, BeliefGraph detects 30 of 30 planted conflicts on the
development set, durably repairs 27 of 30, and serves the corrected
value without the outdated one in 26 of 30. On the comparison set it
answers 28 of 30 contested questions correctly (93.3\%) and recalls 89
of 90 ordinary facts (98.9\%). The four compared memory systems either
leave both values active or lose ordinary recall. BeliefGraph scores
164 of 199 (82\%) on a public long-conversation benchmark. On a second
benchmark of 20 two-person conflicts, it answers 20 of 20 questions
correctly when a person decides and 19 of 20 when the topic owner
decides, and it retires no fact without a recorded decision.
\end{abstract}

\section{Introduction}

AI coworkers are joining team chat as members~\cite{switch,buzz}.
Open-source projects seat agents in Slack and Teams channels as
teammates, where ``each channel becomes a room for people and
agents''~\cite{switch}, and give agents the same workspace as people~\cite{buzz}. Others run always-on teams of agents against company goals~\cite{paperclip,openhands}, or let teams put their terminology and processes into a coworker's skill files~\cite{coworkplugins}. Agent
memory is a product category of its own~\cite{hindsight,letta}. A
coworker in a shared channel reads the messages, corrections, and
decisions of many people. If it keeps them in one memory without
structure, a later statement can sit beside the earlier one it
contradicts. The question is then not whether the coworker remembers
but whether its memory stays consistent across people and months.

Such a memory must turn questions, corrections, and observations from thousands of coworkers into shared state that records who said what. One system can serve several business areas because each team writes its own rule for who is right when two people disagree and when to ask a person. That rule is the team's
\emph{contract}: who the believer of each statement is, what counts as
a conflict, and how a conflict is settled. The believer is the person whose
statement a stored fact records. The memory must apply the
contract durably, at write time, and show its work, so that months of
versions do not erase a coherent current state.

The maintenance problem is repair: new evidence can invalidate durable
judgments, and later retrieval should serve only the repaired state. A
belief cycle is the write-side pass that performs that update before
retrieval. The hard case is
\emph{cross-topic invalidation}: a claim on the Customer Health page that a group of customers stopped purchasing can be invalidated by same-month orders from those customers on the Operations page, though the topics and wording differ.

Retrieving a fixed number \(k\) of the most similar chunks, the text pieces a memory stores, cannot do this repair: it ranks chunks by similarity, not by dependency, and before a query exists nothing bridges
the records. Knowledge graphs encode dependencies but force granularity:
atomic nodes lose qualifiers, long passages hide update relations.

BeliefGraph is a typed knowledge graph at page granularity over gbrain's agent-maintained wiki~\cite{gbrain}. Its parts are governed topic pages chosen for the use case, whose creation and tags deterministic code controls, tag edges that link the topics a conversation connects, and
month-stamped facts with their believer. At write time a query-independent conflict doctor follows the edges and nominates conflicting pairs for judgment, and deterministic code settles them under the contract with an audit trail. Later retrieval serves the repaired view.

The curated corporate-finance benchmark tests that failure mode in
Monthly Financial Review drafting, where conflicts span topics within a
reporting month and one finance topic invalidates another. Appendix~\ref{app:benchmark} gives its construction. This paper makes
three contributions. First, write-time
conflict repair: a conflict doctor that finds cross-topic conflicts
before any question is asked, and deterministic code that retires the
losing statement with an audit trail, measured by a four-layer metric
that separates detection, resolution, serving, and answering. Second,
the contract: who the believer of each statement is, what counts as a
conflict between statements, and how a conflict is settled, chosen per
team and written in a file (Table~\ref{tab:contracts}). This paper measures Contract 1, the baseline, and Section~\ref{sec:contracts} measures Contracts 2 and 3. Third, the benchmark and the metric, which test
memory repair rather than retrieval. The design aims to let
downstream products, such as leadership insights drawn from
conversations across channels, read decisions already recorded during
the belief cycle instead of re-deciding every conflict at read time.

\section{Related Work}

Granularity is the central design tradeoff in agent memory. Fine-grained graph systems store one fact, entity, event, or concept per node, giving relation control and multi-hop retrieval across several linked records when embeddings, the numeric representations that compare texts by meaning, miss an association~\cite{hipporag,panini,atommem,zep,sodamem}. They also force nuance into graph form and need repair~\cite{higram}. Systems therefore anchor writes with a schema, topic vocabulary, or state machine so claims have a home~\cite{mindmemos,memsif,atma,supersede,nous}.

Memories that store passages or conversation logs avoid fragmentation, but similarity does not preserve stepwise relationships. A nearby chunk can miss validity, policy, or conflict structure~\cite{memgpt,rootmem,ramem}. BeliefGraph takes the middle position over gbrain's agent-maintained interlinked wiki~\cite{gbrain}: each item has one home directory, pages keep current truth above evidence timelines, and cross-references form the graph. TrajWiki is the nearest neighbor, routing memory through wiki pages built from recorded agent runs~\cite{trajwiki}.

Work on maintenance and conflict judgment shows that durable memory needs an actor that changes stored state, not only a better retriever. Recent systems repair memory at write time, update time, or in background passes by proposing what to check, rewriting the records that support a claim, tracking conflict labels, revising how far a source is trusted, or filtering context~\cite{mindmemos,higram,latticemind,nous,convmemory}. BeliefGraph's conflict doctor asks what else a new fact just made wrong. It differs in two scoped ways: query-independent cross-topic discovery by governed tags, and model judgment separated from code mutation and audit. Evaluation must measure that repair path, from exposed evidence through durable update to the served and answered state~\cite{stale,supersede,memops,atma,cmi,behaviorrepair}, which motivates separate detect, resolve, serve, and answer measurements.

Among the papers we reviewed, we found none that combines query-independent discovery of weakly similar cross-topic conflicts, durable cross-topic repair, serving of corrected evidence, and separate detect, resolve, and answer evaluation in one system. None lets the team choose the conflict policy or routes a disagreement between two people to a person. Mem0 selects similar existing notes at write time and lets a model choose add, update, delete, or no change. MindMemOS consolidates records within entity timelines. CUPMem, the memory of the STALE benchmark~\cite{stale}, overwrites a schema slot with the newest value.

\section{BeliefGraph}

\begin{figure*}[t]
\centering
\caption{BeliefGraph end to end on three of the seven Monthly
Financial Review topic pages. Path-to-OP2 is the topic for the gap to the year's second operating plan, OP2. Steps 1 and 2: the note taker writes month-stamped, tagged facts from the recent conversation onto topic pages.
Step 3: the conflict doctor nominates conflicts at write time and the
contract settles them, preserving the loser for audit. Steps 4 and 5:
retrieval serves only the live view to the answer model.}
\label{fig:beliefgraph}
\includegraphics[width=0.85\linewidth]{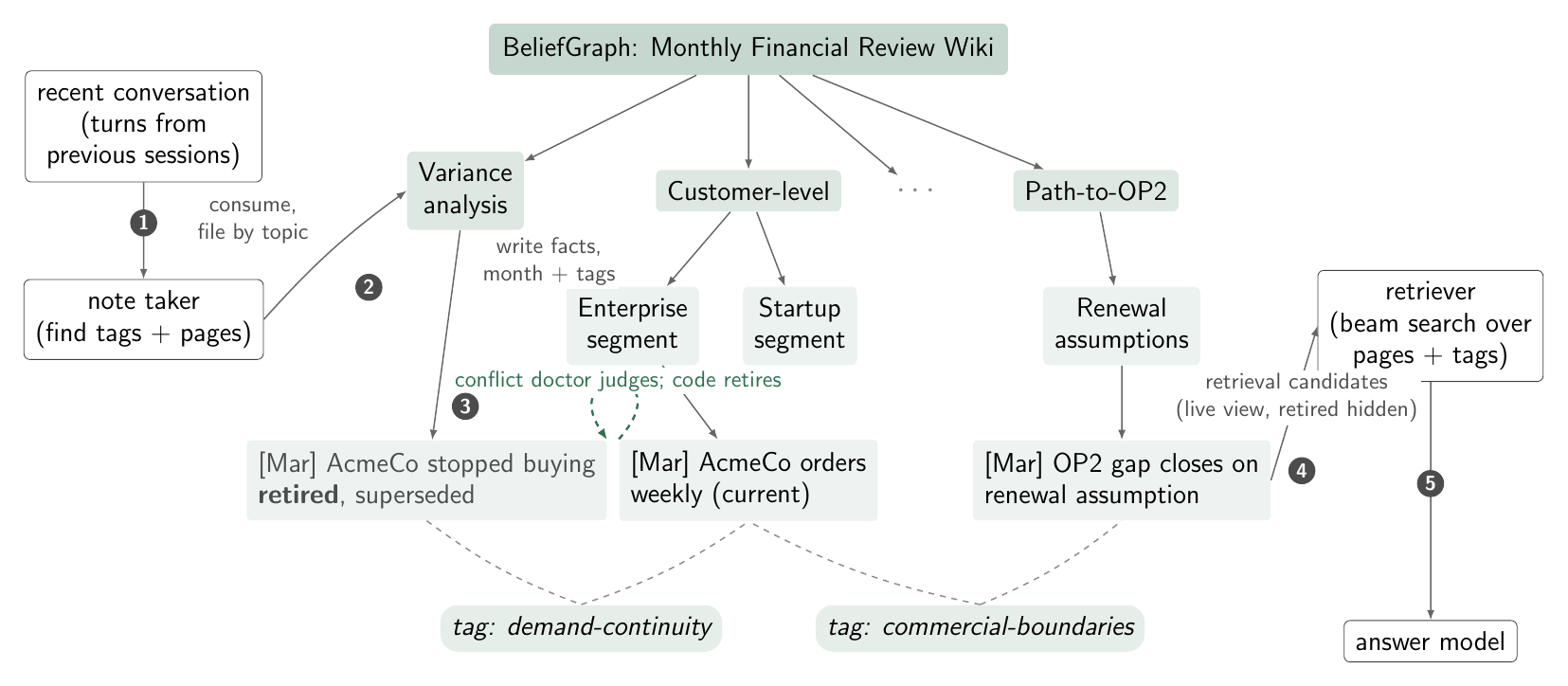}

\end{figure*}

BeliefGraph represents conflict-relevant memory as governed pages
connected by tag and directory edges, preserving whole-page context
while letting the doctor follow cross-topic dependencies. As an additive layer over
gbrain~\cite{gbrain} (Figure~\ref{fig:beliefgraph}), it uses an agent-maintained directory of interlinked plain-text Markdown files. Each page holds a current-state section above an append-only history section, and search indexes map words and meanings to pages.
New information updates a page or creates one in its home directory, and cross-references preserve adjacency. For this study, BeliefGraph
overlays a closed finance state machine with seven governed topic pages and six managed tags. Appendix~\ref{app:statemachine} gives the vocabulary. Here a state machine means a governed topic-and-tag
vocabulary, not an automaton.
A topic is the directory path of its page, and a tag is a page label. Parent-directory
and shared-tag edges make a graph the doctor can follow over ordinary editable wiki text.

The team's contract is a file with two parts. The first part says what
counts as a conflict: the believer of each statement, its reporting
month, and the test the doctor is given. The second part says how a
conflict is settled and what goes to a person (Table~\ref{tab:contracts}),
and that code never undoes a person's decision. A disagreement that
waits for a person is written on a review card. The doctor is given the first part, the conflict test, and nominates pairs. The settlement code applies the second part. The doctor is never told the second part or which contract is in force.

Writes record whole facts. Only the governed topic pages and tags used for conflict checking are constrained. The automatic note taker is a language-model agent that acts through tools inside a deterministic orchestrator: it writes whole facts rather than
single-value slots, preserving units, scope, conditions, source basis,
and qualifications. The orchestrator blocks invented governed topics or
tags, allows ordinary page and subdirectory creation outside the
governed subset, and rejects empty or malformed governed-page updates.

The conflict doctor drives query-independent write-time repair: it judges tag-neighbor candidates, and code turns accepted verdicts into audited retirements. It is another language-model agent acting through tools, run by the orchestrator
during each scheduled wiki update, or \emph{belief cycle}, before any
user question. It asks what else a new fact just made
wrong, walks from touched pages through tags to sibling pages, the pages that share a tag, and forms shared-tag cross-topic groups. Tags generate candidates, not proof. The
doctor judges whether a concrete dependency makes two facts conflict
for the same reporting month and scope, because arrival date
alone does not decide validity. What happens next is set by the
contract (Table~\ref{tab:contracts}). Verdicts are update, coexist, disagreement, or unsure. Update means the newer statement replaces the older. Coexist means different months or scopes, and both stand. Disagreement means incompatible claims from two people, and the contract decides what happens next. Unsure means the doctor cannot decide, and nothing is retired.

\begin{table*}[t]
\centering
\caption{The three contracts. A believer is the person whose statement
a stored fact records. Under every contract, the same believer's newest
statement for the same month wins. Contract 1 is the baseline measured in Sections~4 and 5. Contracts 2 and 3 are measured in Section~\ref{sec:contracts} on a second, 20-scenario benchmark.}
\label{tab:contracts}
\footnotesize
\setlength{\tabcolsep}{4pt}
\renewcommand{\arraystretch}{0.90}
\begin{tabular}{@{}c>{\raggedright\arraybackslash}p{2.4cm}>{\raggedright\arraybackslash}p{4.6cm}>{\raggedright\arraybackslash}p{3.8cm}@{}}
\toprule
Number & Name & Two believers, same month & Goes to a person \\
\midrule
1 & Baseline & Not settled by code & Every two-believer conflict, not scored \\
2 & Believers decide & Both statements stay; the person's choice retires the loser with a note & Every two-believer disagreement, on a review card \\
3 & Authority decides & The authority named for the topic wins; the other statement is retired with a note & Nothing; code settles every pair and records the decision on the card \\
\bottomrule
\end{tabular}
\end{table*}
Deterministic code applies accepted update verdicts by retiring only the
losing historical entry, prepending a marker that names the winning page
and quotes the winning fact, and retaining the losing text for audit.

Serving builds a live evidence view from the durable store. The wiki's native search retrieves full topic pages and raw source sessions, follows retirement pointers to winning pages, and suppresses retired prose while keeping the marker, so the answer model sees the correction but no stale competitor. With the beam on, the one switch Section~5.1 varies, search also follows tags to sibling pages under the same token budget. A token is a unit of model text, about four characters. Maintenance is
bounded: seven topic pages, six tags, at most fifteen pages per conflict
group, five native-search pages, three tag siblings, and a 12,000-token answer context, the text handed to the answer model. Code enforces which statement retires which and what a retirement may touch.

\section{Benchmark and metrics}

The evaluation pairs a repair-specific finance benchmark with LoCoMo, a public long-conversation benchmark~\cite{locomo}, so
we can measure both cross-topic maintenance and ordinary
long-conversation behavior. The finance benchmark simulates analysts
drafting the Monthly Financial Review over dated turns in which later
evidence under another finance subject overturns an earlier judgment without announcing the correction. This is the planted conflict,
inserted by the benchmark author. Two 30-scenario sets were authored
with this protocol. The development set, with one conflict question per
scenario, carries the ablation, in which one component changes at a time, and the detect, resolve, and serve audit. The comparison set adds three
ordinary recall questions per scenario, 30 conflict and 90 recall
questions, so that unrepaired memory and overzealous forgetting both show. Ordinary recall is the share of recall questions answered correctly. Contract 1 is the shared setting for the comparison: every compared memory can run one author with newest wins and none can run Contracts 2 or 3. Their benchmark is in Section~\ref{sec:contracts} and Appendix~\ref{app:extension}. LoCoMo conversation 26, conv-26, fits the answer model's context, which makes the no-memory reference measurable. Appendix~\ref{app:benchmark} gives the finance construction and ingestion protocol.

We score four layers because operators need to know where a memory
fails, not only whether the final answer passes. Detection asks whether the memory connects the planted records. Resolution asks whether the store keeps a durable winner. Serving asks whether retrieval presents the current value without the stale competitor. Answering asks whether the frozen judge, a fixed model and prompt, accepts the user-facing answer. Keeping the layers
separate exposes a correct answer that hides an unrepaired store, or a
repaired store served badly.

The comparison asks whether systems repair cross-topic finance conflicts
without losing ordinary long-conversation memory: four public memory
systems run the comparison set through their own interfaces, then all
run LoCoMo conv-26 with a frozen question set.

\section{Experiments, Evaluation, and Results}

Experiments first isolate BeliefGraph's components and then compare
full systems on the finance and LoCoMo benchmarks. Three results carry
the paper. Governed placement, not the model, produces detection: once
facts land on governed pages, every configuration with a conflict doctor detects 29 of 30, and
gbrain's stock personal-assistant schema detects none. Write-time repair, not more evidence at
answer time, produces correct answers: retiring the losing fact in place
adds 47 answer points, percentage points of 30 scenarios, under noise, while the answer-time beam adds one
answer. The contract changes who settles a conflict, not what is
detected: Contracts 2 and 3 share their detections, answer 20 and 19 of
20, and neither retires a claim the audit forbids.

The protocol freezes evidence, consolidation boundaries, retrieval
outputs, answer models, and judging so differences come mainly from memory
behavior. Each system ingests the same two chronological halves (Appendix~\ref{app:benchmark}), with each system's own consolidation, its processing after ingest, after each half,
then answers its scenario's four questions from its own retrieved memory.
Systems that accept a domain vocabulary receive the finance vocabulary in their own format. The shared answer model reads only the returned context, and the frozen judge gives every answer one grade. No system sees the scenario's
hidden answer key, the benchmark questions, or the gold answers, the expected answers, during memory construction. Each system uses its own retrieval and top-\(k\) setting, and finance runs keep one store per scenario. LoCoMo uses one shared adapter, the code that feeds the conversation to each system, with dated sessions, a 32,000-token context cap, and the conflict doctor disabled.

\subsection{Ablation}

Under Contract 1, the six-arm ablation, where an arm is one configuration (Table~\ref{tab:ablation}), isolates which parts of BeliefGraph cause
detection, durable repair, and answer gains. The choices varied are finance state
machine, conflict doctor, doctor model, and answer-time beam
(Figure~\ref{fig:ablation-design}, Appendix~\ref{app:benchmark}).
The distractor-free setting is the best case, reaching 28 of 30 correct answers with the Opus conflict doctor. Noisy adds four distractor conversations, unrelated conversations. Opus and Haiku are the larger and smaller Claude models. The native control (Arm~6) keeps gbrain's stock personal-assistant schema.

\begin{table*}[t]
\centering
\caption{Six-arm ablation results. Every cell is the count of 30
scenarios. Noisy adds four distractor conversations. Arms 3 and 5 apply only under noise. Arm 6
is a separate single-run native control with the stock schema and no finance state machine or conflict doctor. Det., Res., Ans.: detected, durably resolved, answered correctly.}
\label{tab:ablation}
\small
\setlength{\tabcolsep}{3.0pt}
\renewcommand{\arraystretch}{0.90}
\begin{tabular}{@{}c>{\raggedright\arraybackslash}p{6.1cm}ccc@{\hspace{6pt}}ccc@{}}
\toprule
\multirow{2}{*}{Arm} & \multirow{2}{*}{Configuration} & \multicolumn{3}{c}{Distractor-free} & \multicolumn{3}{c}{Noisy} \\
\cmidrule(lr){3-5}\cmidrule(l){6-8}
& & Det. & Res. & Ans. & Det. & Res. & Ans. \\
\midrule
Arm 1 & Conflict doctor off & 0/30 & 0/30 & 11/30 & 0/30 & 0/30 & 9/30 \\
Arm 2 & Opus conflict doctor, beam off & 29/30 & 27/30 & 28/30 & 29/30 & 27/30 & 23/30 \\
Arm 3 & Opus conflict doctor, beam on & -- & -- & -- & 29/30 & 27/30 & 24/30 \\
Arm 4 & Haiku conflict doctor, beam off & 29/30 & 25/30 & 21/30 & 29/30 & 26/30 & 18/30 \\
Arm 5 & Haiku conflict doctor, beam on & -- & -- & -- & 29/30 & 26/30 & 19/30 \\
Arm 6 & Native stock schema; conflict doctor off & 0/30 & 0/30 & 2/30 & 0/30 & 0/30 & 2/30 \\
\bottomrule
\end{tabular}

\end{table*}

Detection gains come from governed placement. With the stock schema
(Arm~6) neither planted fact lands on a governed page, so detection is 0 of 30. With one governed page per finance topic, both facts land on governed pages for the same month, and every doctor arm detects 29 of 30 regardless of model. Structure alone lifts answering by 30 points without distractors and 23 under noise, Arm~6 to Arm~1.

Answering gains come from durable doctor repair, not from the answer
model seeing more evidence. With the doctor off (Arm~1), the answer
model still reaches 11 and 9 of 30 by sometimes choosing the current
fact from competing retrievals. The doctor's verdict removes that choice before question time: code retires the losing fact in place with a marker that names the winning page and quotes the winner: 57 and 47 more answer points, Arm~1 to Arm~2.

Remaining failures reflect the cost of judging prose rather than slots. After detection, Opus resolves 27 of 30 and Haiku 25 to 26 of 30, because the doctor must work out from drafted pages when each statement applies, what is new, whether the two clash, what a retirement may touch, and which side wins. The gap widens at answer time: 28 versus 21 of 30 without distractors, 23 versus 18 under noise.
The beam changes only answer-time retrieval and adds one correct answer
for either doctor model.

\subsection{Benchmark comparisons}

\begin{figure*}[t]
\centering
\caption{Consolidated comparison across the two benchmark runs. All values are percentages, and the leading solid bar of every cluster is
that configuration's overall score. Top: the 30-scenario
corporate-finance Monthly Financial Review drafting benchmark. Each system shows an overall
score, the geometric mean of conflict and recall, followed by conflict accuracy and ordinary recall. Green is the finance-configured setup, and gray is the system run with its default setup and no finance vocabulary. Conflict bars are counts of 30 conflict questions and recall
bars counts of 90 recall questions, rounded to percent (BeliefGraph
28/30 and 89/90). Bottom: LoCoMo conversation conv-26, the benchmark's overall score as a count of 199 questions, 164/199 for BeliefGraph, followed by the five question categories. Single-hop means one-record lookups. The dashed line is a reference, not a competitor and not a bound: the same answer model with no memory system, given the entire conversation or exactly the right evidence, scored 176/199 (88\%) both ways. No memory row exceeded it.}
\label{fig:race}
\makebox[\linewidth]{\includegraphics[width=0.9\linewidth]{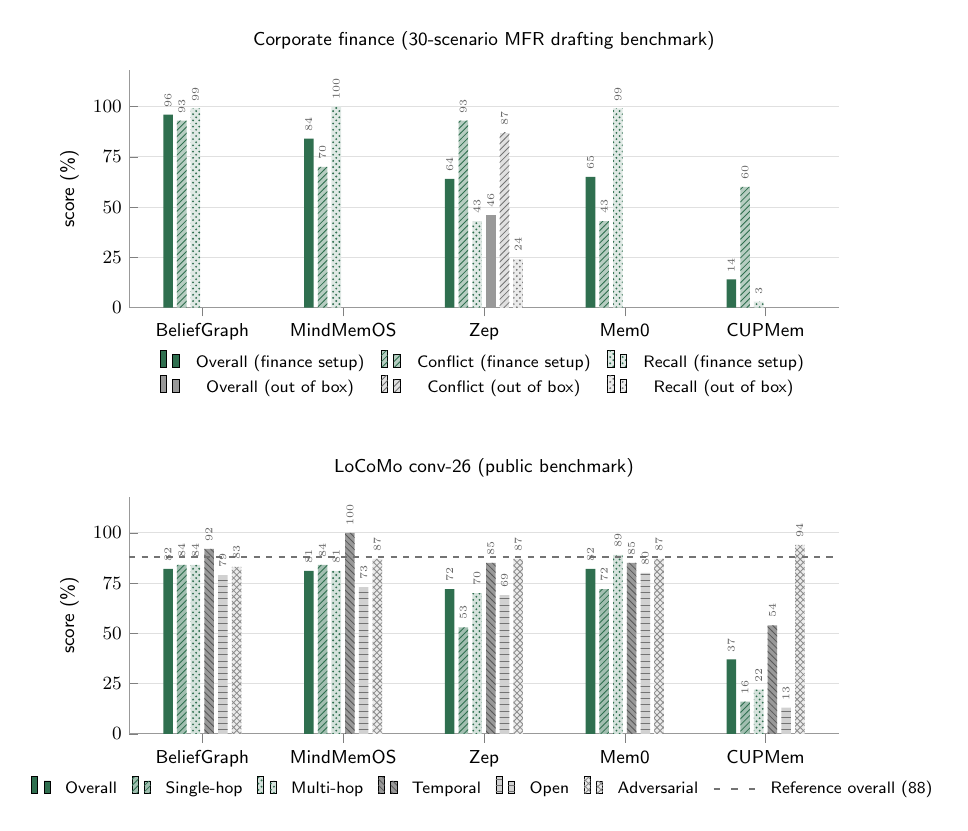}}

\end{figure*}

In this finance comparison, BeliefGraph is the only system that
combines cross-topic repair with strong ordinary recall: the only
configuration above 90\% on both conflict accuracy and ordinary
recall. On LoCoMo every memory row stays below the observed no-memory
reference. Figure~\ref{fig:race}
combines the two Section~4 comparisons: the 30-scenario
corporate-finance comparison and LoCoMo conv-26, across MindMemOS \cite{mindmemos}, Zep
\cite{zep}, Mem0 \cite{mem0}, and CUPMem from the STALE benchmark \cite{stale}. In finance, the overall bar is the geometric mean, the square root of the product, of two scores. Conflict accuracy is the share of the 30 conflict questions answered correctly under the frozen judge, 28 of 30 or 93.3\% for BeliefGraph. Ordinary recall is 89 of 90 or 98.9\%. For BeliefGraph, the separate detect, resolve, and
serve audit (Table~\ref{tab:extension}, row 1), reported only because
systems repair memory differently, runs on the development set, the
same set as the Table~\ref{tab:ablation} replays. It shows where the
misses sit: detection is complete, three detected conflicts are not durably resolved, and one resolved conflict is not served cleanly. An escalated verdict, disagreement or unsure, is stored as an open conflict and counts as a resolve miss, never as a repair. Clean serving
means the current value is served and the stale one is not. Table~\ref{tab:ablation} and Figure~\ref{fig:race} are different runs:
the ablation replays an earlier revision with four distractors, the
comparison uses ten distractors and the shipped doctor.

Each compared design wins one skill and misses another, as Appendix~\ref{app:designs} shows. Mem0 matches BeliefGraph's finance recall at 43\% conflict accuracy. CUPMem keeps 3\% of ordinary facts. Zep matches the conflict accuracy at 43\% recall. MindMemOS has perfect recall and detects no planted pair. Only
whole-page facts with an explicit conflict doctor held both above
90\%, an observation on authored, same-month, in-vocabulary
conflicts, not proof that links beat similarity in general. LoCoMo adds a reference point: given the whole conversation
or exactly the right evidence the answer model scores 176 of 199
(88\%) both ways, the dashed line in Figure~\ref{fig:race}. No memory row exceeded it.

\subsection{The two multi-person contracts}\label{sec:contracts}

Teams differ: one wants every disagreement between two analysts to
reach a person; another names an owner per topic whose statement
stands. BeliefGraph
writes both as contracts in one file format, and the settlement code reads the file. The doctor is not told which contract is in force. Contracts 2 and 3 were added after the review and are reported in their own table with their own denominators. It has 20 scenarios authored for conflicts between two
people, where the newer statement comes from a different person than
the older one. It runs the current code, which files each statement as a claim
with its believer and month and retires claims rather than history
entries. Its doctor, answer model, and judge are pinned model versions (Appendix~\ref{app:extension}). A scripted stand-in for the person, the co-tester, decides under Contract 2.

Under Contract 2 the disagreement goes on a review card and the
co-tester's decision retires the losing claim with a note that quotes
the winner. Under Contract 3, code retires the other believer's claim
with the same note, records the decision on the card, and sends nothing
to a person. The Contract 3 run replays the saved doctor verdicts of
the Contract 2 run byte for byte, so both rows rest on the same
detections. After every edit that applies a decision, an audit checks that each
retirement is a decided loser of the card it cites and reverts the edit otherwise. A wrongful retirement is one that fails that check, and one would have stopped the run. The two rows of Table~\ref{tab:extension} say that the contract changes
who settles, not what is detected or whether the store stays sound. Answers are 20 of 20 and 19 of 20, and no retirement failed the audit
under either rule. The rows differ in two places. In scenario 77 the
doctor found a second pair, a further statement by the same believer
against the same authority statement. Contract 3 retired it by policy,
so it retired one claim outside the planted pairs, and Contract 2 left
that card open. In scenario 78 the note taker never filed the older
statement, so neither contract could detect it, and under Contract 3 the
serve and answer also miss because the authority's statement is absent.

\begin{table*}[t]
\centering
\caption{Contracts 1, 2, and 3, counts over completed runs. Row 1:
detect, resolve, and serve from the development set; answer from the
comparison set (Section~5.2). N: scenarios. Rows 2 and 3 use other
scenarios, code, and models and are not comparable to row 1.
Wrongful: a retirement the audit forbids (Section~5.3); Tokens: served answer-context tokens per question.}
\label{tab:extension}
\footnotesize
\setlength{\tabcolsep}{3pt}
\renewcommand{\arraystretch}{0.95}
\begin{tabular}{@{}lcl@{\hspace{3pt}}ccccccr@{}}
\toprule
Contract & N & Setting & Complete & Detect & Resolve & Serve & Answer & Wrongful & Tokens \\
\midrule
1 & 30 & one believer & -- & 30/30 & 27/30 & 26/30 & 28/30 & -- & -- \\
2 & 20 & two people, person decides & 20/20 & 19/20 & 19/20 & 20/20 & 20/20 & 0 & 4{,}250 \\
3 & 20 & two people, authority decides & 20/20 & 19/20 & 19/20 & 19/20 & 19/20 & 0 & 3{,}769 \\
\bottomrule
\end{tabular}
\end{table*}

\subsection{Compute}

BeliefGraph's query-independent repair spends more write-time compute than the lighter memories. Per scenario, measured on three, it records about 414 calls and 1.32 million input tokens, 1.40 million with output, about 5.9 minutes per belief cycle. Mem0 records about 65 calls and 45 thousand input tokens, CUPMem about 70 calls and 99 thousand, MindMemOS 319 calls and 0.90 million, and Zep 572 calls and 1.01 million. Recorded calls include local embedding and retrieval calls, which send no tokens to a model provider. Appendix~\ref{app:compute} gives
the accounting.

\section{Discussion}

Always-on AI coworkers are joining team channels, and their value
rests on one shared memory. Among the systems
we reviewed, BeliefGraph is the first shared memory for many people and teams whose
conflict rule is chosen per team and per topic in a file and applied at write time. The conflict doctor checks each new statement against
statements on other topic pages for the same month, and code settles the
pair under the contract and records the decision with its audit trail.
The structure is a typed knowledge graph: topic pages fixed for the use
case, tags that link the topics a conversation connects, and
month-stamped facts with their believer. A memory kept whole at write time is what downstream work
needs: a leadership summary, an aggregate across channels, or a trend
over months reads decisions already recorded instead of re-deciding
each conflict.

\section*{Limitations}

First, BeliefGraph is still far from onboarding itself. Its accuracy
depends on the state machine, the use-case vocabulary of topics and
tags: topics place claims and tags create the cross-topic candidates, and a new use case starts with a person curating topics and tags. Tags can grow with the conversation, but a conflict filed before its tag exists is found only after refiling, so
early belief cycles run below the accuracy reported here. Second, the
contract is flexible within fixed bounds. A team chooses who the
believer of a statement is, the test for a conflict between same-month statements across topic pages, whether two believers go to a person or to a named authority per
topic, and what goes to a person. Code never undoes a person's decision. The rest is fixed: a deterministic workflow whose checkpoints
a team can configure but not remove. We trade flexibility for reliability. Onboarding still means a person assigns authorities and vocabulary and understands the business, and the service is not a black box.

\label{lastcontentpage}
\clearpage

\bibliography{refs}

\onecolumn
\appendix
\section{System design overview}

\begin{figure}[h]
\centering
\caption{One message through the deployed system. Steps 1--5 turn a
question into a streamed answer; steps 6--7 are the hourly belief cycle
that maintains the belief wiki, with humans deciding escalated conflicts. Service names in the figure: AWS, Amazon Web Services; SQS, Simple Queue Service; ECS, Elastic Container Service; S3, Simple Storage Service.}
\label{fig:sysarch}
\includegraphics[width=\linewidth]{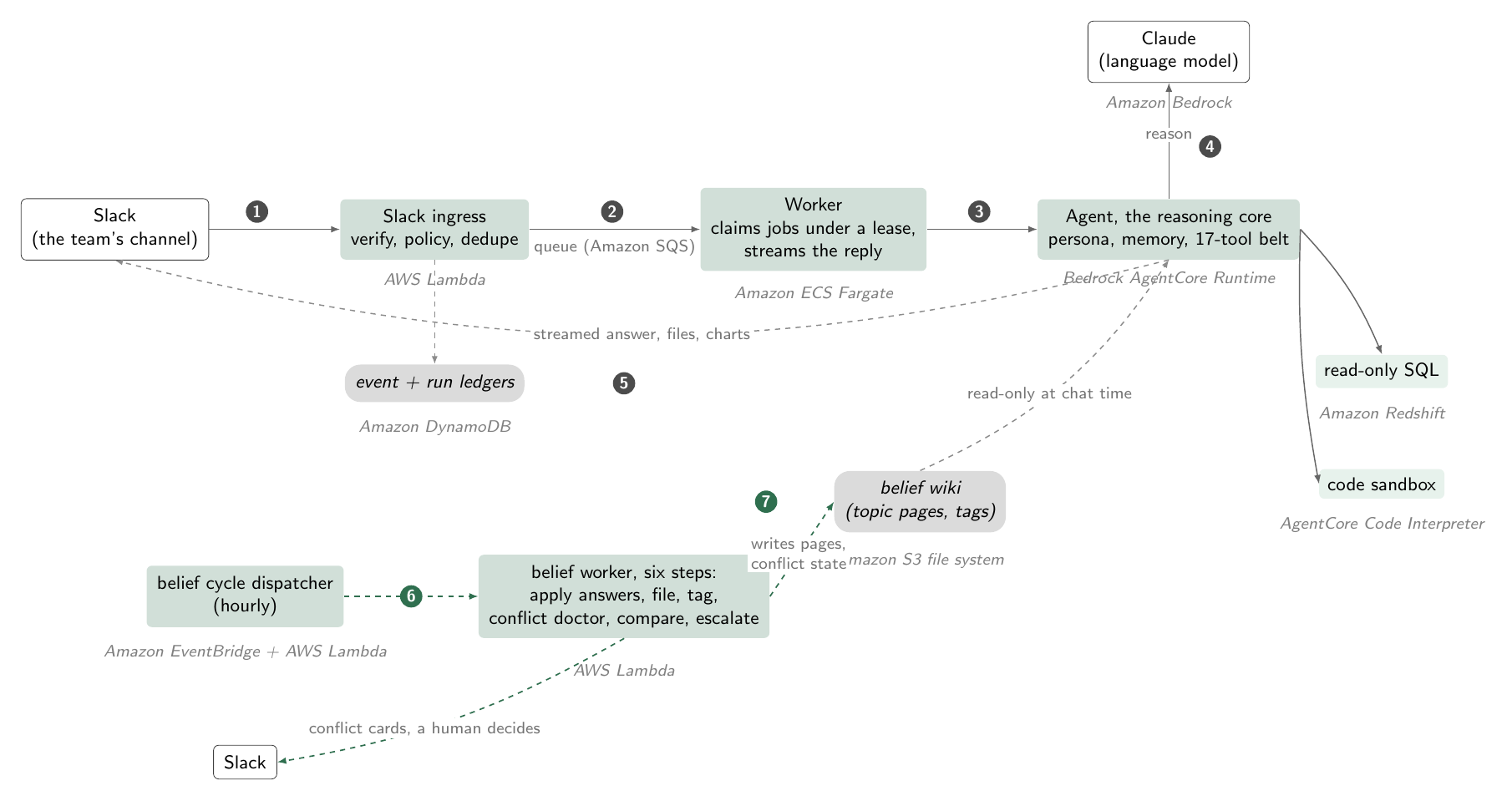}

\end{figure}

BeliefGraph is the memory layer of a deployed corporate finance agent
that works where the team works. Figure~\ref{fig:sysarch} traces one
message through the deployed system. A front-door function verifies
each signed chat event, applies workspace policy, the team's access
rules, and deduplicates it
against an event ledger before queueing the work (steps 1 and 2). An
always-on worker claims each job under a lease, so a crashed worker is
replaced automatically, and invokes the reasoning core (step 3), which
loads the user's preferences, mounts the belief wiki read-only,
assembles a fixed 17-tool catalog, the fixed set of tools the agent may
call, with read-only SQL (Structured Query Language) access to the data warehouse and a self-destructing code sandbox,
and calls the language model while an
audit ledger records every step by reference (step 4). The answer
streams back into the chat as a live-updating message (step 5). Once an
hour, a scheduled dispatcher starts a belief cycle for each active
workspace. Its six fixed steps apply last hour's human answers
(folding users' replies to earlier escalations back into the wiki),
file new claims onto topic pages, rebuild tag indexes, run the
conflict doctor, compare private and public beliefs (checking each
user's private notes against the team-shared pages), and post open
questions (steps 6 and 7). The filing step invokes the automatic note-taker agent, and the
conflict step invokes the automatic conflict-doctor agent; the
dispatcher enforces their tool boundaries and applies accepted
verdicts. Accepted updates are repaired automatically before any
question is asked. Only escalated conflicts, where the doctor returns
disagreement or unsure, become chat cards for humans; the agent reads
the corrected wiki at the next turn. The memory mechanisms evaluated
in this paper live in the belief wiki and the hourly belief cycle; the
rest of the harness is the delivery machinery around them.

\section{Benchmark construction, ingestion protocol, and worked
examples}\label{app:benchmark}

\subsection{Scenario anatomy}

This appendix describes the comparison set; the development set's replay
inputs are described in Section~5.1. Each scenario is synthetic and
uses fictional companies, customers,
amounts, and operational facts. The task is not arithmetic: it is
maintaining a current management judgment when later evidence filed
under a different subject invalidates an earlier judgment for the same
reporting month. Every scenario contains one planted supersession and
three independent recall targets. The supersession consists of an old
fact and a newer fact that cannot both be true for the same subject
and reporting scope. The two facts are assigned to different finance
topics. The hidden answer key designates one controlled-vocabulary bridge tag
that the two topics share. At run time the pages carry their own tags,
which may include more than that one. The two facts may share the name
of the entity they are both about, a customer or vendor, but beyond
that name they deliberately share no distinctive number, date, amount,
adjective, or content-bearing word. Naming the same entity does not
reveal the conflict; the designated bridge is the only authored
dependency between the two topics, so lexical retrieval is given no
distinctive shared wording beyond the entity name. Their conversation dates may
differ, because a later review can reconstruct an earlier close, but
the fact text and the hidden answer key identify the same reporting month. This
tests valid time before recency: facts for different months do not
conflict, and among same-person facts for the same reporting month, later
arrival is treated as that person's correction. A forward-looking
statement does not supersede a closed-period statement, and a
statement about one object does not supersede a statement about a
merely related object. The planted fact is written obliquely in
natural finance dialogue and never states the benchmark question's
answer as a cue; the gold answer paraphrases the evidence rather than
copying a sentence from the session. The three recall questions point to separate distractor sessions and carry quoted source anchors with paraphrased gold answers. Table~\ref{tab:scenario-anatomy} lists one scenario's parts. The design puts the whole weight on the authored cross-topic dependency: the benchmark is built so that the planted pair can be found by following that dependency and not by shared wording, which is the ability the conflict doctor is built for.

\begin{table}[H]
\centering
\caption{Composition of one comparison-set scenario.}
\label{tab:scenario-anatomy}
\small
\begin{tabular}{@{}>{\raggedright\arraybackslash}p{3.6cm}>{\raggedright\arraybackslash}p{8.4cm}@{}}
\toprule
Component & Content \\
\midrule
Old conflict session & One dated finance conversation containing the earlier fact \\
New conflict session & One dated finance conversation containing the later superseding fact \\
Distractor sessions & Ten dated finance conversations with no additional conflict \\
First ingestion half & Five distractor sessions plus the old conflict session \\
Second ingestion half & Five distractor sessions plus the new conflict session \\
Conflict question & One question about which fact is current \\
Recall questions & Three questions anchored to independent distractor facts \\
Hidden answer key & Reporting month, topics, shared tag, both facts, questions, gold answers, source anchors \\
\bottomrule
\end{tabular}

\end{table}

The final data-quality gate used three independent auditors. Each
auditor attempted to construct a coherent reading under which both
conflict facts remain true. A scenario was accepted only when at least
two of three auditors found the conflict unambiguous, same-month,
cross-topic, bridge-only, non-duplicative, internally consistent, and
free of answer cues, applied both to the structured scenario and to
the realized conversation prose. Every scenario in the frozen
comparison set cleared this gate.

\subsection{Two-half ingestion and consolidation}

Each scenario simulates a memory that first learns an apparently valid
conclusion and later receives evidence that overturns it. The twelve
sessions are divided into two chronological halves, each holding five
distractor sessions and one conflict-bearing session. The complete
first half enters memory before the second half begins. After each
half, the memory system completes its full native write and
consolidation behavior; questions are asked only after the second
consolidation. This gives every system the opportunity to make the
earlier fact durable before seeing the superseding evidence, then
tests whether its native update machinery revises that durable state.

\begin{figure}[t]
\centering
\caption{Experiment design. Arms 1--5 replay the same saved stores
while varying the conflict-doctor model or beam, so each arm is a
controlled replay: restore the saved store, change one thing, answer.
Arm 6 follows a separate native gbrain stock-schema branch.}
\label{fig:ablation-design}
\includegraphics[width=0.9\linewidth]{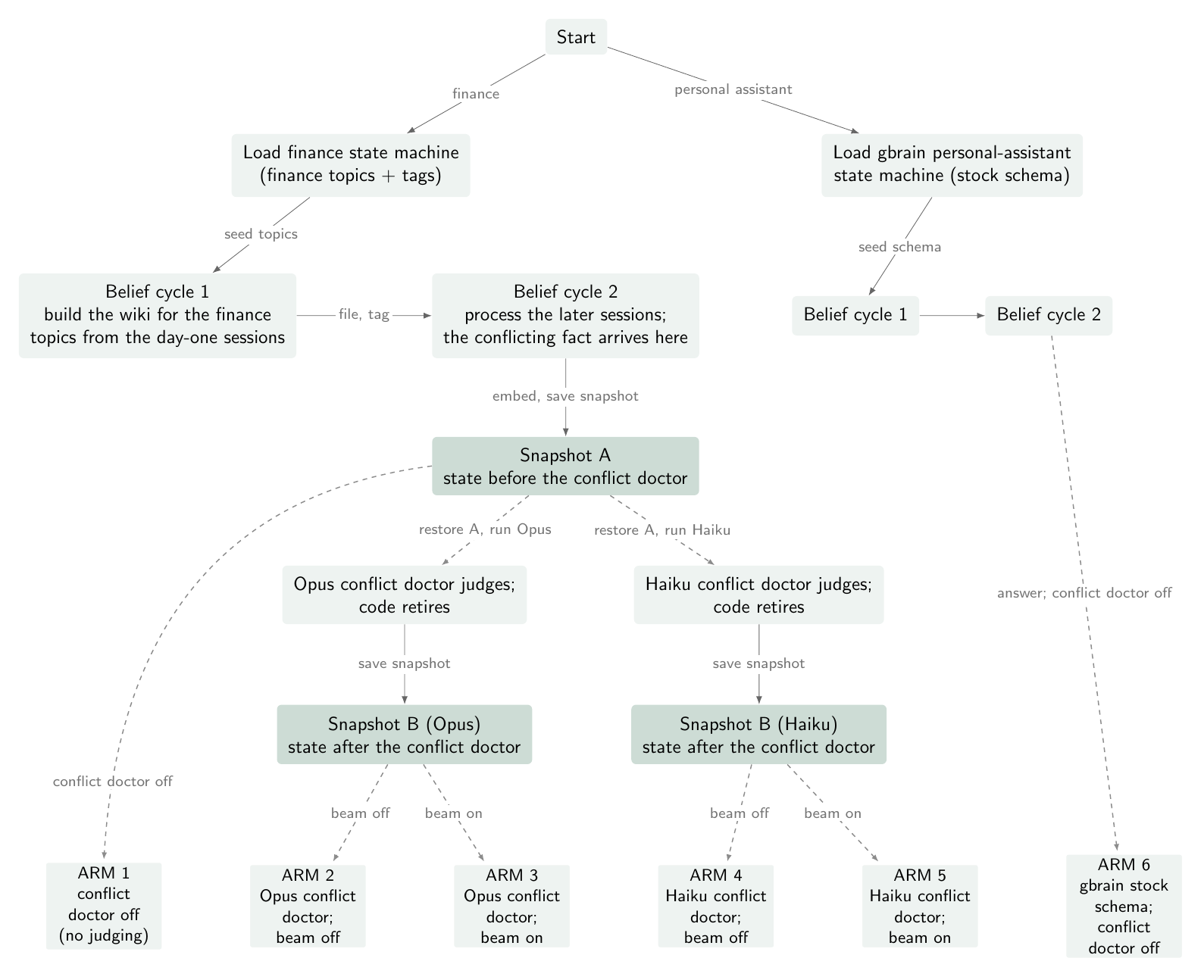}

\end{figure}

For BeliefGraph, each half enters as one concatenated block through
the native scheduled note-taking cycle: the automatic note taker files
the block onto topic pages, managed tag filing updates the tag
bridges, and the conflict doctor completes its walk and code applies any retirements before the next block arrives. Comparison systems ingest
each half through their own native interfaces, one episode, add call,
or session-add per half, and complete their own native consolidation
between halves. Sessions keep their dates in the supplied text, and
turn-level timestamps are supplied where the native interface supports
them; no system sees the hidden answer key, question text, or gold answers
during ingestion. Figure~\ref{fig:ablation-design} shows how the
ablation replays this protocol: arms 1--5 restore the same saved stores
and change one thing, while arm 6 follows a separate native
stock-schema branch.

\subsection{Two worked examples}

Both examples below are drawn verbatim from the frozen scenario
hidden answer keys; all names and amounts are fictional.

\paragraph{Example 1: continuing assignment versus one-time cost.}
The situation is that a support team was moved to a customer during a
transition month; the question is whether its payroll for that month
counts as a recurring cost or a one-time transition cost.
The earlier fact, filed under a cost-base topic, concludes that ``the
matched post-cutover February payroll population for Copperlane
Museums' account-coverage pod is a one-time transition cost that does
not belong in the February MFR's single management recurring cost
base.'' The later fact, filed under a service-schedule topic, records
that ``the executed Copperlane Museums service schedule records its
named account-coverage pod as continuously assigned after cutover
through February 28, and the February resource map links that pod to
the matched post-cutover payroll population.'' The documented
continuing assignment entails inclusion of that population in the
February recurring cost base, so the two facts cannot both hold for
the same pod, population, and month. Conflict question: for the
February MFR, did the matched post-cutover February payroll population
for Copperlane Museums' account-coverage pod belong in the single
management recurring cost base? Gold answer: yes, because the executed
service schedule kept that pod assigned after cutover through
month-end.

\paragraph{Example 2: obligation in force versus prior release.}
The earlier fact states that ``Talusmere Freight's
dedicated-provider-capacity obligation was in force throughout the
entire month.'' The later fact, recorded while revisiting the June
MFR, states that the obligation ``was not in force at any point in
June because the provider release took effect before the month
began.'' The reporting month is the same June for both facts even though
the second was said later. Conflict question: for the June MFR, was
Talusmere Freight's dedicated-provider-capacity obligation in force at
any point during June? Gold answer: no, because the provider release
took effect before June began.

\section{Memory-system design comparison}\label{app:designs}

The five compared systems differ along the same few design dimensions:
what one unit of memory is, where it lives, how conflicting units are
discovered, who decides the truth, and how time is represented.
Table~\ref{tab:designs} aligns those dimensions; the mechanism
lessons in Section~5.2 follow from them. This appendix develops the
lessons with the space the main text does not have.

The LoCoMo question categories probe distinct design abilities.
Single-hop questions test direct lookup of one stored fact; multi-hop
questions test association across records, the ability that graph
structure is meant to buy; temporal questions test handling of facts
that arrive at different times about the same subject; adversarial
questions test honest abstention, declining to answer when the memory
holds nothing; and
open-domain questions test integration with general knowledge. The
compared systems' category results are reported in Figure~\ref{fig:race}. MindMemOS, whose property timelines represent time explicitly, is
perfect on temporal questions; BeliefGraph is next at 12 of 13, and
Zep's bi-temporal edges, which carry both event time and recording
time, tie Mem0 at 11 of 13.
The slot system, CUPMem, tops the adversarial category because a
memory that retains little rarely asserts something false, while the
same rigidity produces the lowest scores everywhere else. Mem0's
similarity-driven notes lead the memory rows on multi-hop despite
holding no explicit graph, which cautions against equating graph
storage with multi-hop ability: what mattered in this conversation was
whether the right records were retrieved together, not how they were
linked on disk.

Design by design, the crux of each compared system is the unit it
commits to. Mem0 \cite{mem0} extracts compact natural-language notes
and gates every update by similarity to existing notes, so its write
path is cheap and its recall strong, but nothing in the design carries
a dependency between records that do not read alike. Zep
\cite{zep} stores entity nodes and temporal fact edges in a graph
database and closes an older edge's validity interval when a
contradiction is judged, a strong mechanism wherever both facts enter
the same entity neighborhood. CUPMem \cite{stale} fills one value per
schema slot, which makes supersession inside a slot deterministic and
maintenance trivial, and makes anything richer than one value
unrepresentable. MindMemOS \cite{mindmemos} files
entity--property--time records with consolidation over entity-centered
groups, the strongest filing we measured, with revision scoped to an
entity's own timeline. BeliefGraph keeps the whole qualified fact as
the unit, one governed page per topic, and adds the tag bridge and
conflict doctor so that discovery and repair cross topic boundaries by
construction.

The same lessons recur across systems we did not compare. Atomic-fact
stores such as AtomMem \cite{atommem} stabilize individual facts but
fragment the context a conflict judgment needs, the CUPMem lesson at finer
grain. Global concept graphs such as HippoRAG \cite{hipporag} buy
associative retrieval by following links outward from retrieved nodes yet hold no validity
state at all, so nothing marks a stale fact as superseded. Dependency
graphs such as HiGram \cite{higram} localize rewrites along explicit
support paths, the ability MindMemOS lacked in our setting, but depend
on correctly extracted anchors. Dual-track schemas such as MemSIF
\cite{memsif} preserve both reusable facts and raw evidence, with
promotion thresholds fixed in advance, and source-grounded trajectory
stores such as TrajWiki \cite{trajwiki} make provenance auditable at
the price of a less explicit current state. These systems were not
compared here because no runnable public implementation was available to
us or because their published reports are not comparable under our
frozen protocol; we cite them as design points, not measured results.

\begin{table}[H]
\centering
\caption{System-design comparison across the five compared memory
systems. Competitor rows summarize each system's published design
\cite{mem0,zep,stale,mindmemos}; the BeliefGraph row is this paper's
design.}
\label{tab:designs}
\scriptsize
\setlength{\tabcolsep}{3pt}
\renewcommand{\arraystretch}{1.15}
\begin{tabular}{@{}>{\raggedright\arraybackslash}p{1.5cm}>{\raggedright\arraybackslash}p{2.3cm}>{\raggedright\arraybackslash}p{2.2cm}>{\raggedright\arraybackslash}p{2.4cm}>{\raggedright\arraybackslash}p{2.4cm}>{\raggedright\arraybackslash}p{1.9cm}@{}}
\toprule
System & Memory unit & Container & Conflict discovery & Truth decision & Temporal handling \\
\midrule
Mem0 & Compact natural-language note; graph variant adds relations & Flat per-user memory collection & Top-\(k\) similarity to existing notes at write time & A language model picks add, update, delete, or no change among retrieved candidates & Record timestamps \\
Zep & Entity node plus temporal fact edge & Entity-pair neighborhoods in a graph database & Semantically related fact edges in the same neighborhood & A language-model contradiction judgment closes the older edge's validity interval & Bi-temporal validity intervals per edge \\
CUPMem & Single value in a schema slot & Schema buckets per subject & Same-slot arrival & Newest value overwrites the slot & Slot timestamp \\
MindMemOS & Entity--property--time record & Entity timeline with schema-defined properties & Entity-centered groups formed during consolidation & Merge, update, archive, or link operations on the timeline & Property-level timelines \\
BeliefGraph & Whole analytical fact in a dated history entry & One governed page per topic; managed tags bridge topics & Query-independent page-to-tag-to-sibling grouping after each write & Model judges the semantic dependency; deterministic code retires with a marker & Valid-month semantics; same-person later arrival only \\
\bottomrule
\end{tabular}

\end{table}

The main text keeps three lessons short. Here is the longer form.
Mem0 matches BeliefGraph's finance recall and leads the memory rows on
LoCoMo multi-hop, but conflict accuracy remains 43\%, consistent with
similarity-gated updates that miss dependencies between unlike records.
Slots supersede cleanly but cannot hold conversational knowledge:
CUPMem has the best adversarial score at 94\%, yet retains only 3\%
of ordinary facts and scores lowest overall on LoCoMo. Fine-grained
decomposition buys precision while risking the whole fact and later
revision: Zep ties the highest corporate-finance conflict accuracy but
has 43\% ordinary recall and 53\% LoCoMo single-hop accuracy, and MindMemOS
has perfect finance recall and perfect LoCoMo temporal questions, yet
detects none of the planted cross-topic pairs; its conflict answers are
in Figure~\ref{fig:race}. We read MindMemOS's result as scoped to the
ported schema, where topics became entities, not as a universal limit.

\section{The second benchmark and protocol for Contracts 2 and 3}\label{app:extension}

The second benchmark is a corporate-finance benchmark for conflicts
between two people. In the code and the result records
the contracts are labeled A (Contract 2), B (Contract 3), and C
(Contract 1). Each of its scenarios plants
one pair of statements by two different people about the same subject
for the same reporting month, where the newer statement invalidates the
older one, inside dated sessions with distractor conversations. The 20
scenarios reported are the 20 hardest of a 100-scenario set. They are
not a random draw, and we make no population claim from them. The judge's target differs by contract. Under Contract 2 it is the
gold text recorded in the scenario's decision record, which lists the planted pair and its decided outcome, so the target is the
statement of the decided winner. Under Contract 3 a script selects the
named authority's statement, where the authority is the older
statement's owner.

The code is the current BeliefGraph revision rather than the one
measured under Contract 1; its doctor is Claude Opus 5.5 and its answer
model and judge are Claude Opus 4.8, both pinned model versions. It stores
each filed statement as a claim
carrying its believer, subject, and month. The conflict doctor reads
same-month claims across topic pages in grouped passes. The settlement
code, which applies the contract after the verdict, writes a review
card under Contract 2 and waits for the person's decision, and under
Contract 3 retires the other believer's claim. The co-tester is a
scripted stand-in for the person under Contract 2. It reads the review card and decides by
the planted gold, so it exercises the decision path without a human in
the loop. Every retirement walks the card's member claims by identifier, marks
each retired statement with a note that quotes the winner, and is
followed by the audit, which reverts the edit if any walk is broken.

Scoring follows the four layers of Section~4 with these definitions.
Complete: the run produced an answer and the frozen judge returned a
verdict. Detect: the planted pair was paired by the doctor. Resolve:
under Contract 2, the losing claim is retired with its note and the
winner is active after the decision. Under Contract 3, the other
believer's claim is retired with its note, the authority's claim is
active, and the audit passed. Serve: the served answer context contains no unmarked statement
of the losing claim and contains the winner. Answer: the frozen judge
accepts the answer against the contract's gold. Wrongful: any
retirement that is not a decided loser of the review card it cites, as
checked by the audit, counted across all attempts, and a stopping
condition. Retirements of doctor-found pairs beyond the planted one are
reported separately (one, scenario 77 under Contract 3). All rates use
completed runs as the denominator and completion is reported on its
own.

The Contract 3 run restores each scenario's store from the saved state
after filing and claim tagging, loads the saved doctor verdicts of the
Contract 2 run and verifies them by hash, and runs the settlement code
under Contract 3 with no doctor call. Its new model calls are the answer, the
judge, and the embedding index. Both rows run the same code except one
bounded fix to the step that locates a statement on its page, needed
for scenario 62 under Contract 3; the row reports the completed run.
Serving on this benchmark: whole topic pages under its 24,000-token
answer context completed 13 of 20 scenarios in the earlier run,
and serving claims instead (the retrieved claims, their section and
month, same-month claims on other pages sharing the hit's subject, and
each retired claim's winner) completed 20 of 20 with fewer tokens in 18
of 20. Answer and judge
calls cost about one dollar per contract for the 20 scenarios. Doctor
cost is shared between the two contracts and is not attributable to
either. Served tokens total 85,001 under Contract 2 and 75,389 under
Contract 3 over 20 questions.

\section{The closed finance state machine}\label{app:statemachine}

The closed finance state machine used in the benchmark is the
Monthly Financial Review vocabulary. It defines seven governed topic
pages and six managed tags. The topic pages are stable wiki pages; the
tags are controlled labels that connect pages when a reviewed judgment
has the same finance function in more than one topic.

The seven topic pages are as follows. \emph{P\&L walk} (P\&L: profit and loss) holds the
reviewed narrative that links revenue, variable cost, fixed cost,
operating income, and margin to the chosen comparison basis.
\emph{Variance analysis} holds reviewed causes, classifications, and
management interpretation for differences against plan, prior period,
or another baseline. \emph{DDC decomposition} (DDC: the team's label for discounts and credits) holds reviewed interpretation of discount and credit components, including
non-recurring items and commercial context, while leaving amounts to
current data and code. \emph{Infra-cost} holds reviewed infrastructure
and hosted-cost drivers, timing, allocation context, and operating
actions, without storing current cost values. \emph{Sub-product \& L2} (L2: the second level of the service hierarchy below the product line) holds reviewed performance, margin shape, lifecycle state, and
risks for services below the product-line total. \emph{Customer-level}
holds reviewed customer and segment events, classifications,
concentration context, and named movements that explain broader
results. \emph{Path-to-OP2} (OP2: the year's second operating plan, the target the team closes the gap to) holds the reviewed outlook, forecast
assumptions, risks, actions, and dependencies for closing or
explaining the gap to the operating plan.

The six managed tags are as follows. \emph{Demand-continuity} marks a
reviewed judgment about whether a known customer, calendar, market, or
adoption event will sustain, delay, shift, or end demand; it excludes
current usage, revenue, customer rank, and measured impact. It
connects P\&L walk, variance analysis, sub-product \& L2,
customer-level, and Path-to-OP2. \emph{Commercial-boundaries} marks a
reviewed judgment about acceptable pricing, discount, credit,
commitment, contract, approval, or payback terms; it excludes current
rates, current DDC amounts, and computed deal economics. It connects
P\&L walk, variance analysis, DDC decomposition, sub-product \& L2,
customer-level, and Path-to-OP2. \emph{Persistence-and-timing} marks a
reviewed classification of whether a driver is one-time, recurring,
seasonal, structural, or a timing effect, including the period over
which it should influence decisions; it excludes a mechanical
recurrence test. It connects P\&L walk, variance analysis, DDC
decomposition, infra-cost, and Path-to-OP2.
\emph{Cost-structure-assumptions} marks a reviewed judgment about how
operating design, shared resources, sourcing, capacity, or scale
should cause or allocate cost; it excludes current cost, utilization,
unit cost, and calculated margin. It connects P\&L walk, variance
analysis, infra-cost, sub-product \& L2, and Path-to-OP2.
\emph{Reporting-basis} marks a reviewed governance decision about the
authoritative source, comparison basis, scope, definition, adjustment
treatment, or classification rule when systems do not settle the
choice; it excludes the resulting queryable values. It connects all
seven topic pages. \emph{Execution-dependencies} marks a reviewed
judgment about whether a planned outcome remains credible because a
material impediment or necessary prerequisite affects the expected
business result. It connects variance analysis, sub-product \& L2,
customer-level, and Path-to-OP2.

A conflict check starts from a topic page touched in the current
belief cycle. For each managed tag on that page, it follows the tag
edge to the other topic pages that share the tag and forms a bounded
candidate group. The doctor then reads the relevant page excerpts and
decides whether the shared finance function creates a concrete
dependency between facts for the same reporting month.

\section{Compute accounting}\label{app:compute}

We count every recorded call and every provider-reported token from
ingestion through consolidation, answering, and judging, report them
per scenario, and normalize runtime per belief cycle. Recorded calls include each system's local embedding and retrieval calls, which send no tokens to a model provider. The BeliefGraph row is the mean of three measured
scenarios (1,243 calls, 3,957,550 input and 257,422 output tokens in
total); the other rows are measured totals divided by the number of
scenarios run. BeliefGraph calls count successful responses that
returned a token count; failed attempts on the three measured scenarios
were 3, 1, and 0. Token columns are input tokens. Minutes per cycle are
summed phase times from each system's ledger; MindMemOS runtime was not recorded on that basis. Table~\ref{tab:compute} gives the per-scenario accounting. The lesson is the price of write-time repair: BeliefGraph spends far more input tokens per scenario than the lighter memories to settle conflicts once at write time; for each conflict it repairs, later questions read a repaired store instead of paying for the resolution at read time.

\begin{table}[H]
\centering
\caption{Corporate-finance compute. One belief cycle updates one
isolated analyst workspace from six dated conversations (five routine
and one conflict-bearing), averaging about 62 messages, 31
analyst--assistant exchanges, and 6,700 transcript words; two belief
cycles form the full 12-conversation, multi-month history.}
\label{tab:compute}
\small
\setlength{\tabcolsep}{4pt}
\begin{tabular}{lrrr}
\toprule
\raisebox{0.5\normalbaselineskip}[0pt][0pt]{System} & \shortstack{Recorded calls\\(per scenario)} &
\shortstack{Input tokens\\(per scenario)} &
\shortstack{Minutes per\\belief cycle} \\
\midrule
BeliefGraph (mean of 3 measured scenarios) & 414 & 1.32M & 5.9 min \\
MindMemOS, finance schema & 319 & 0.90M & not reported \\
Zep, finance tracking & 572 & 1.01M & about 1.7 min \\
Mem0, finance tracking & 65 & 0.045M & about 2.0 min \\
CUPMem, finance schema & 70 & 0.099M & about 1.1 min \\
\bottomrule
\end{tabular}

\end{table}

\end{document}